\pdfoutput=1

\documentclass[10pt,twocolumn,letterpaper]{article}

\usepackage[pagenumbers]{paperstyle}

\usepackage[T1]{fontenc}
\usepackage{multirow}
\usepackage{array}
\usepackage{placeins}  %

\newif\ifsupp
\newcommand{\suppref}[2]{\ifsupp\cref{#1}\else Appendix~#2\fi}
\newcommand{\mainref}[2]{\ifsupp\cref{#1}\else #2 of the main paper\fi}

\renewcommand{\paragraph}[1]{\vspace{.5em}\noindent\textbf{#1}}

\newcommand{\sr}[2]{#1\%{\scriptsize(#2/20)}}

\newcommand{\extra}{ExTra\xspace}
\newcommand{\pizero}{$\pi_0$\xspace}
\newcommand{\pifive}{$\pi_{0.5}$\xspace}
\newcommand{\cmd}{\textbf{Cmd}\xspace}
\newcommand{\nxt}{\textbf{Next}\xspace}

\definecolor{linkblue}{rgb}{0.21,0.49,0.74}
\usepackage[pagebackref,breaklinks,colorlinks,allcolors=linkblue]{hyperref}

\supptrue  %

\title{Camera is All You Need:

Teaching VLA Contact-rich Manipulation without Force Sensors}
\author{%
Wenrui Xie$^{1,*}$ \quad Ziyu Wan$^{2,*}$ \quad Jialong Li$^{1}$ \quad Davide Tateo$^{1}$\\
Maj Stenmark$^{1}$ \quad Lin Zhao$^{2}$ \quad Volker Krueger$^{1}$\\[0.4em]
{\normalsize $^{1}$Lund University \qquad $^{2}$National University of Singapore}\\[0.3em]
{\small $^{*}$Equal contribution}}

\begin{document}
\twocolumn[{%
\renewcommand\twocolumn[1][]{#1}%
\maketitle
\begin{center}
\includegraphics[width=\textwidth]{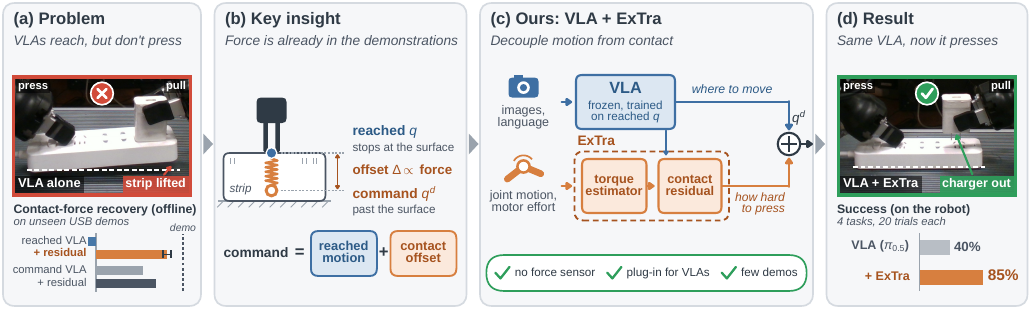}
\captionof{figure}{\textbf{Concept of \extra.}
(a) A VLA alone reaches the target but does not press hard enough.
(b) On a compliant arm, the command is the reached motion plus a contact offset proportional to the force.
(c) \extra predicts the motion with a VLA trained on reached positions and the offset with a lightweight residual on estimated external torque.
(d) This restores the demonstrated contact force and raises the success of \pifive on four real-robot tasks from 40\% to 85\% (\cref{tab:main}).
}
\label{fig:teaser}
\end{center}
\vspace{6pt}}]

\begin{abstract}
Vision-language-action models (VLAs) have become remarkably capable at visually guided manipulation, yet they still struggle with contact-rich tasks such as insertion and pressing, which depend on how hard the robot presses as well as where it moves. The usual remedy is to add force/torque sensors or tactile skins and feed their readings to the policy, adding cost and hardware. We argue that the force is already in the demonstrations. On a compliant arm, pressing means commanding a position the arm cannot reach, so the demonstrations record a small contact offset between the commanded and the reached position. We present ExTra (External-Torque Residual Adaptation), which uses this offset to decouple motion from contact: a VLA trained on reached positions predicts where to move from images and language, and a lightweight residual predicts the contact offset from external joint torque, estimated from the robot’s own joint motion and motor effort. ExTra needs no force sensors, few demonstrations, and no change to the VLA architecture. On four real-robot contact-rich tasks, it more than doubles the success rate of $\pi_{0.5}$, from 40\% to 85\%, improves all three VLAs we tested, and carries over to a second robot with a different compliant controller.
\end{abstract}

\section{Introduction}
\label{sec:intro}
Pretrained on large and diverse robot data, vision-language-action models (VLAs) now locate objects, align parts, and chain multi-step manipulation directly from camera images and a language instruction~\cite{brohan2023rt2,oxe2024,octo2024,kim2024openvla,liu2025rdt,black2024pi0,bjorck2025gr00t,intelligence2025pi05}. Contact-rich tasks remain a weak spot. Inserting a plug or pressing a button succeeds only when the robot applies the right force, not merely when it arrives at the right place.

To close this gap, most force-aware VLAs extend the robot's sensing. They feed readings from a wrist force/torque sensor or tactile skins to the policy~\cite{yu2025forcevla,liu2025factr,li2026fm,li2026favla,huang2025tactile,huang2026taf,paresmorlans2026fact}, which adds hardware and cost to every robot and a new input that can disturb the priors of a pretrained VLA~\cite{yu2025forcevla,zhang2025tavla}. Sensorless variants derive force from the robot's own motor signals instead~\cite{zhang2025tavla,oh2026factr2}. Whether sensed or estimated, however, force is treated purely as an input, and the VLA is left to discover on its own how its actions should produce it.

We collect demonstrations by teleoperating the robot with handheld VR controllers and record, at every step, both the commanded joint positions and the positions the arm actually reaches.
Our key observation is that these demonstrations already encode the force. 
A compliant arm behaves like a spring around its commanded position: to press against a surface, the operator commands a target slightly beyond it, the arm stops at the surface, and the remaining gap sets how hard it presses. 
This gap, a small \emph{contact offset} between where the arm was commanded and where it actually got, is known in prior work as the command--reach disparity~\cite{wong2026beyond,li2026beyond}; it closely follows the external joint torque (Sec.~\ref{sec:disparity}). Prior work has shown that policies trained on reached positions instead of commands lose much of their contact-rich performance~\cite{wong2026beyond,li2026beyond}. 
We find that sensing does not compensate for this in VLAs: force-aware VLAs such as TA-VLA~\cite{zhang2025tavla} and FACT~\cite{paresmorlans2026fact}, trained on reached positions, almost never finish a task despite observing sensor-based external torque (Sec.~\ref{sec:label}). A torque observation cannot replace the disparity missing from the label. Learning from commands instead keeps the offset, but merges it into one target with the motion it rides on. The offset spans millimetres while the motion spans centimetres, so a single policy fitting both is dominated by the motion and reproduces the offset only partially (Sec.~\ref{sec:restore}). Neither label suits a single policy: reached positions omit the contact offset, and commands bury it in the motion.

We introduce \extra (External-Torque Residual Adaptation), which turns this offset into a way to decouple motion from contact. The VLA, trained on reached positions, decides where the arm should go from what it sees and is told; a small residual network adds the contact offset, inferred from external joint torque; and their sum is sent to the compliant controller as the command. Each part is learned from the signal that explains it: motion from vision, and the offset from the torque it is approximately proportional to. Unlike conventional residual policies, which correct a base that already predicts the full action~\cite{silver2018residual,wu2026vtbridge}, \extra deliberately trains the base on reached positions, so that the residual's target is essentially the contact offset itself; this choice of base label is what makes the decoupling work (Sec.~\ref{sec:restore}).

To set the offset, the residual must feel how strongly the environment pushes back, and \extra provides this without a torque sensor: it estimates external joint torque from the arm's own joint motion and motor effort with an established model-based observer. This estimate serves the residual as well as sensor-based external torque does (Sec.~\ref{sec:signal}). \extra therefore adds no sensor beyond the cameras a VLA already uses: the contact signal comes from the joint positions and motor effort that the arm's controller already reports. It also needs only a few demonstrations and no change to the VLA.

On four contact-rich KUKA iiwa tasks, \extra improves every VLA we evaluate and outperforms sensor-based force-aware VLAs, even with one base VLA and residual shared across tasks; the gains carry over to a UR5e.

Our contributions are:
\begin{itemize}
    \item \textbf{Analysing action labels for VLAs in contact-rich manipulation.}
    Studying both standard and force-aware VLAs, we show that neither label suits a single policy: trained on reached positions, VLAs lose contact behaviour even when they observe torque; trained on commands, they reproduce only part of the contact offset.

    \item \textbf{\extra, a plug-in framework that decouples motion from contact.}
    We introduce \extra, which teaches existing VLAs to apply contact force without force sensors or changes to their architecture, and show that the decoupling, not the residual alone, drives the gain.

    \item \textbf{Real-robot validation across VLAs and robots.}
    On four contact-rich tasks on a KUKA iiwa, \extra raises $\pi_{0.5}$ from 40.0\% to 85.0\%, improves all three VLAs we test, and outperforms force-aware VLAs that read torque sensors; on a UR5e with a different compliant controller, it improves the same VLAs on two of these tasks. We further show that \extra works with a single base VLA and a single residual shared across all four tasks.
\end{itemize}
\section{Related Work}
\label{sec:related}

\paragraph{Sensor-Based Force-Aware VLAs.}
Most force-aware VLAs give the policy an additional contact signal from wrist force/torque sensors or tactile skins, as force prompts, fused features, or force-conditioned action generation~\cite{huang2025tactile,huang2026taf,li2026fm,li2026favla,liu2025factr,yu2025forcevla,zhang2025vtla,bi2025vlatouch,cheng2025omnivtla}.
FACT~\cite{paresmorlans2026fact} traces contact failures to imprecise fine actions and
insensitivity to force, and adds low-noise sampling and structured force conditioning;
ForceVLA2~\cite{li2026forcevla2} has the policy output hybrid force--position commands.
These methods change what the policy observes or outputs, and all require dedicated force sensing.

\paragraph{Contact Force in Action Labels.}
Force is also present in what a policy imitates. 
ACT~\cite{zhao2023act} is trained on leader-arm commands, which carry the command--reach disparity. Wong~\etal~\cite{wong2026beyond} show that training ACT on follower states instead removes contact behaviour and that torque inputs can restore it, which we find does not carry over to fine-tuned force-aware VLAs (Sec.~\ref{sec:label}); Li~\etal~\cite{li2026beyond} report a similar drop for $\pi_{0.5}$ and reweight command labels by the command--state gap. DexForce~\cite{chen2025dexforce}, Adaptive Compliance Policy~\cite{hou2025adaptive}, and CompVLA~\cite{kim2026compvla} construct such force-carrying labels explicitly, converting measured interaction forces into position or compliance targets.
In all of these, a single policy learns both where to move and how hard to press, and most require dedicated force sensing. \extra keeps the two apart and needs no force sensor.

\paragraph{Sensorless Force-Aware Manipulation.}
Other approaches obtain contact feedback from the robot's own actuation.
TA-VLA~\cite{zhang2025tavla} derives joint torque from motor current and adds torque
tokens, temporal history, and auxiliary prediction objectives to a VLA, but raw current
mixes external torque with gravity, inertia, and friction. Learned estimators model and
subtract the free-motion dynamics instead: FACTR~2~\cite{oh2026factr2} trains an LSTM on
contact-free motion, LETS~\cite{guo2026lets} learns residual corrections to model-based
dynamics, and FWBC-VLA~\cite{zhang2026fwbc} uses a learned residual-torque estimator that
reads measured joint torque. Their accuracy depends on how well the training motions cover those at deployment.
Classical methods identify rigid-body dynamics, drive gains, and friction from
contact-free motion~\cite{atkeson1986estimation,gautier1991base,swevers1997optimal,gautier2014gains,albender2005gms} and estimate
external torque with momentum
observers~\cite{deluca2005sensorless,haddadin2017collisions,wahrburg2018current}.
\extra builds its torque estimate on this established route, and finds it more accurate than learned estimators fit to the same data (Sec.~\ref{sec:signal}).

\paragraph{Residual Learning for Contact-Rich Manipulation.}
Residual policies have long been used to adapt a base policy's actions to physical
interaction~\cite{silver2018residual,johannink2019residual,ankile2025imitation,yuan2025policydecorator,ankile2025residual}, and recent work brings
this idea to force-aware VLAs. ForceRFT~\cite{wang2026forcerft} learns force-conditioned
residuals with reinforcement learning, ForceDelta-VLA~\cite{dong2026forcedelta} distils
contact corrections from a force-conditioned teacher, and VT-Bridge~\cite{wu2026vtbridge}
learns a residual from demonstrations on top of a frozen, command-trained VLA. In each
case the residual corrects a base that already predicts the full action, so motion and
contact stay entangled in the base and the residual learns whatever error is left over.
\extra uses the residual for a different purpose: to decouple contact from motion. The
base VLA is trained on reached positions, so it carries the motion alone, and the
residual's target is essentially the contact offset itself, a quantity tied directly to external
torque. This enables motion prediction and contact-producing corrections to be learned separately, without teacher distillation or residual reinforcement learning.

\section{Method}
\label{sec:method}
\begin{figure*}[t]
\centering
\includegraphics[width=1\textwidth]{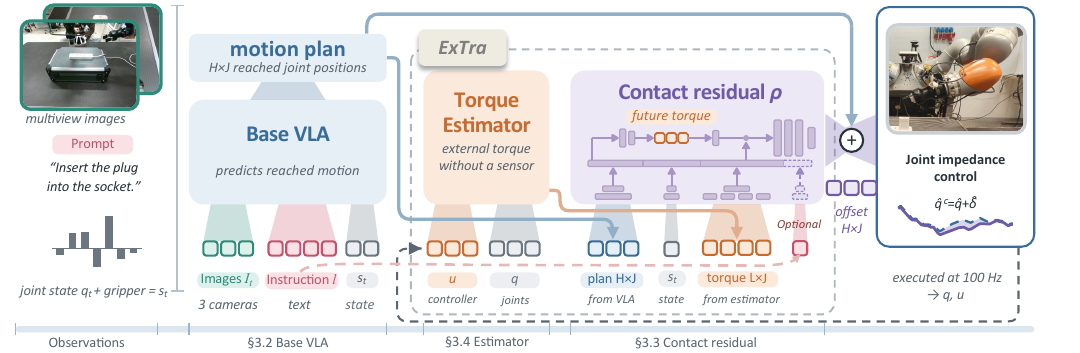}
\caption{\textbf{Overview of \extra.} The base VLA, fine-tuned on reached positions and then frozen, predicts a motion plan from images, language, and robot state. \extra adds two components: a torque estimator that computes external joint torque from motor effort and joint motion at 100\,Hz without a torque sensor, and a contact residual $\rho$ that maps the motion plan, robot state, and estimated torque history to a contact offset. The offset is added to the plan, and the compliant controller executes the first ten commands before replanning. $J$ is number of joints, with 7 on the iiwa, 6 on the UR5e, and 14 with both arms.}
\label{fig:overview}
\end{figure*}

\extra decouples motion from contact (\cref{fig:overview}). 
A VLA predicts where the arm should go from images, language, and robot state, and a lightweight residual adds the contact offset, predicted from external joint torque that an observer estimates from joint motion and motor effort. 
The VLA is first fine-tuned on reached positions and then frozen, and the residual is trained to predict the gap between the demonstrated command and the frozen VLA’s prediction.

\subsection{Command--Reach Disparity}
\label{sec:disparity}
Each demonstration records multi-view images $I_t$, a language instruction $\ell$, and
the robot state $s_t$, together with two joint positions at every policy step.
At step $t$, the commanded joint position $q^c_t \in \mathbb{R}^J$ is issued,
where $J$ is the number of arm joints; the controller drives the arm toward it during
the following interval, and the measured joint position $q_{t+1} \in \mathbb{R}^J$ is
where the arm actually arrives. We define the command--reach disparity as
\begin{equation}
  \Delta_{t+1} = q^c_t - q_{t+1}.
  \label{eq:disparity}
\end{equation}
In free space the arm tracks the command within one interval and $\Delta_{t+1}$ remains
small, whereas in contact the environment stops the arm short of the command, leaving
$\Delta_{t+1}$ nonzero. Command supervision uses $q^c_t = q_{t+1} + \Delta_{t+1}$ as the
training target, whereas reached-position supervision uses $q_{t+1}$, excluding the
disparity.

To understand the physical meaning of this disparity, let $e_t=q^c_t-q_t$ denote the controller deflection, and let $\tau^{ext}$ be the external joint torque exerted by the environment on the arm.
We can rewrite \cref{eq:disparity} as
\begin{equation}
    \Delta_{t+1}=e_{t+1}+(q^c_t-q^c_{t+1}).
    \label{eq:split}
\end{equation}
During contact the commanded position changes little between consecutive steps, so $q^c_t-q^c_{t+1}\approx 0$ and $\Delta_{t+1}\approx e_{t+1}$.
Under quasi-static contact, where joint velocities and accelerations are negligible, the external torque balances the controller's restoring torque $f(e)$:
\begin{equation}
    \tau^{ext} \simeq -f(e).
    \label{eq:force}
\end{equation}
Joint impedance control and joint-space admittance control, two standard compliant schemes for contact-rich manipulation~\cite{hogan1985impedance,albuschaffer2007unified,keemink2018admittance}, both give $f(e)=K e$ at quasi-static contact, with $K$ the joint stiffness.
Substituting \cref{eq:force} into \cref{eq:split}, we obtain
\begin{equation}
    \Delta_{t+1} \simeq -K^{-1}\tau^{ext},
    \label{eq:disp_torque}
\end{equation}
with $\tau^{ext}$ evaluated at step $t{+}1$.
The command--reach disparity is therefore a direct proxy for external joint torque, which motivates learning the contact offset from torque.

\subsection{Visual-Language Motion Prediction}
\label{sec:decoupled}

The base VLA predicts a horizon-$H$ chunk of reached joint positions, the motion plan:
\begin{equation}
    \hat Q_t=\pi(I_t,\ell,s_t)
       =\hat q_{t+1:t+H}.
    \label{eq:base}
\end{equation}
We fine-tune a pretrained VLA with reached-position supervision rather than command supervision, so that it learns the motion alone and leaves the contact offset to the residual. We use the backbone's standard action prediction objective and freeze the VLA after fine-tuning.

Our primary backbone, \pifive, takes images, language, and robot state without torque input. We also evaluate the force-aware backbones TA-VLA~\cite{zhang2025tavla} and FACT~\cite{paresmorlans2026fact}, which keep their torque/force conditioning.

\subsection{Torque-Conditioned Contact Residual}
\label{sec:residual}
The contact residual $\rho$ is a lightweight network that predicts the contact offset from three inputs: the current robot state $s_t$; the history of estimated external joint torque over the last $L$ steps, $T_t=\{\hat\tau^{ext}_{t-i}\}_{i=0}^{L-1}$ (\cref{sec:estimator}); and the motion plan expressed relative to the current joint position, $P_t=\{\hat q_{t+k+1}-q_t\}_{k=0}^{H-1}$, where $\hat q_{t+k+1}$ is the frozen VLA's prediction from \cref{eq:base}.
For each step $k=0,\ldots,H-1$ of the plan, $\rho$ outputs a joint-space contact offset $\hat\delta_{t,k}\in\mathbb{R}^{J}$, which is added to the motion plan to give the commanded joint position $\hat q^c_{t+k}$ sent to the compliant controller:
\begin{align}
    \hat\delta_{t,0:H-1}
        &=\rho(s_t,T_t,P_t), \label{eq:residual}\\
    \hat q^c_{t+k}
        &=\hat q_{t+k+1}+\hat\delta_{t,k}. \label{eq:command}
\end{align}

We construct the residual's supervision target from the demonstrated commands and the frozen VLA's predictions:
\begin{align}
    \delta^\star_{t,k}
       &=q^c_{t+k}-\hat q_{t+k+1} \nonumber\\
       &=\Delta_{t+k+1}+\big(q_{t+k+1}-\hat q_{t+k+1}\big).
    \label{eq:target}
\end{align}
The first term is the command–reach disparity; the second is the frozen VLA's small error in predicting reached positions, which any learned base leaves and the residual therefore also corrects.
To build the residual's training set, we run the frozen VLA on its training episodes, draw one flow-matching~\cite{lipman2023flow} sample per frame with a fixed seed, and cache the resulting predictions.

\paragraph{Architecture.}
The residual $\rho$ is a small multilayer perceptron with three input branches; every branch is a two-layer MLP with SiLU~\cite{elfwing2018silu} activations.
The torque branch first maps each of the $L{=}31$ torque frames $\hat\tau^{ext}_{t-i}\in\mathbb{R}^{J}$ to a 32-dimensional feature with a shared per-frame MLP, then concatenates the frames in temporal order and compresses them to 64 dimensions, so the network sees how the contact torque evolves rather than only its current value.
The plan branch flattens the relative motion plan $P_t\in\mathbb{R}^{H\times J}$ ($H{=}50$) and encodes it to 64 dimensions, and the state branch encodes $s_t$ to 32 dimensions.
From the concatenated 160-dimensional feature, an auxiliary branch predicts the external torque of the next ten frames, $\hat\tau^{ext}_{t+1},\ldots,\hat\tau^{ext}_{t+10}$; this prediction, with gradients stopped, is encoded to 64 dimensions and concatenated as well.
The concatenated 224-dimensional feature passes through a three-layer, 512-unit head and a linear output layer that produces the $H\times J$ contact offsets.
The output layer is zero-initialized, so the untrained residual leaves the motion plan unchanged.
The network has 1.02\,M parameters and reads neither images nor the current controller deflection.

\paragraph{Learning.}
We train the residual with a mean-squared error loss between $\hat\delta_{t,k}$ and the target $\delta^\star_{t,k}$, computed over the valid steps of each chunk and normalized per joint to account for differences in scale.
A second mean-squared error term, weighted by 0.5, supervises the auxiliary branch with the estimated torque of the next ten frames.
Gaussian noise on the torque input and dropout are used for regularization.
For each task and base VLA, a separate residual is trained on cached base predictions with the VLA frozen; with AdamW~\cite{loshchilov2019adamw} (learning rate $10^{-3}$, batch size 256) for 3000 steps, this takes about four minutes on one A100 GPU.

\paragraph{Execution.}
At inference time, the commanded positions $\hat q^c_{t+k}$ of \cref{eq:command} are sent to the joint compliant controller.
We execute the first $H_e=10$ steps of the corrected plan before replanning with updated observations and torque history.
Gripper actions are provided directly by the base VLA.

\subsection{Sensorless External-Torque Estimation}
\label{sec:estimator}
The torque input $\hat\tau^{ext}$ is estimated from the joint motion and the motor effort $u\in\mathbb{R}^{J}$ that the controller already reports, commanded joint torque on the KUKA and motor current on the UR5e, without any torque sensor.

We model the robot dynamics as
\begin{equation}
    \scalebox{0.87}{$\displaystyle
    (M(q)+B)\ddot q+C(q,\dot q)\dot q+g(q)
    +\tau_F(q,\dot q,h)+b
    =K_u u+\tau^{ext},$}
    \label{eq:dynamics}
\end{equation}
where $M$, $C$, and $g$ are the rigid-body terms, $B$ the reflected rotor inertia, $b$ a torque offset, $K_u=\operatorname{diag}(\kappa_1,\ldots,\kappa_J)$ the drive gains, and $\tau_F$ viscous, Coulomb, and Maxwell-slip friction~\cite{albender2005gms}, whose internal states $h$ capture the pre-sliding hysteresis near zero joint velocity that dominates during quasi-static contact.
For fixed Maxwell-slip element widths, the dynamics are linear in the parameter vector $\vartheta$, which collects the base inertial parameters~\cite{gautier1991base}, the rotor inertias, the friction coefficients, and the offsets:
\begin{equation}
    \Phi(q,\dot q,\ddot q,h)\,\vartheta=K_u u+\tau^{ext}.
    \label{eq:regressor}
\end{equation}
We identify $\vartheta$ and $K_u$ from about 13 minutes of contact-free robot motion, where $\tau^{ext}=0$, by constrained least squares.

At runtime, we estimate $\tau^{ext}$ with a generalized momentum observer~\cite{deluca2005sensorless,haddadin2017collisions}, which takes no joint accelerations as input.
With $p=(M+B)\dot q$, its output is
\begin{equation}
    \begin{split}
    r(t) &=K_O\big[p(t)-\hat{p}(t)\big], \\
    \hat{p}(t) &= p(0)+\int_0^t
       \big(K_u u+C^\top\dot q-g-\tau_F-b+r\big)\,\mathrm{d}s,
    \end{split}
    \label{eq:observer}
\end{equation}
where $\hat{p}$ is the momentum predicted by the dynamics model (\cref{eq:dynamics}) with $r$ in place of the unknown $\tau^{ext}$, $K_O$ is a positive diagonal gain matrix, and $r(0)=0$.
With accurate model terms, the observer satisfies
$\dot r=K_O(\tau^{ext}-r)$, and we use $\hat{\tau}^{ext}=r$ as the external-torque estimate.

The estimate is a cleaner contact signal than the command--reach disparity itself: during free motion the disparity also reflects tracking lag, inertia, and friction, whereas the observer compensates for these effects and responds mainly to contact.
\section{Experiments}
\label{sec:experiments}
\begin{figure*}[t]
    \centering
    \includegraphics[height=0.403\textwidth]{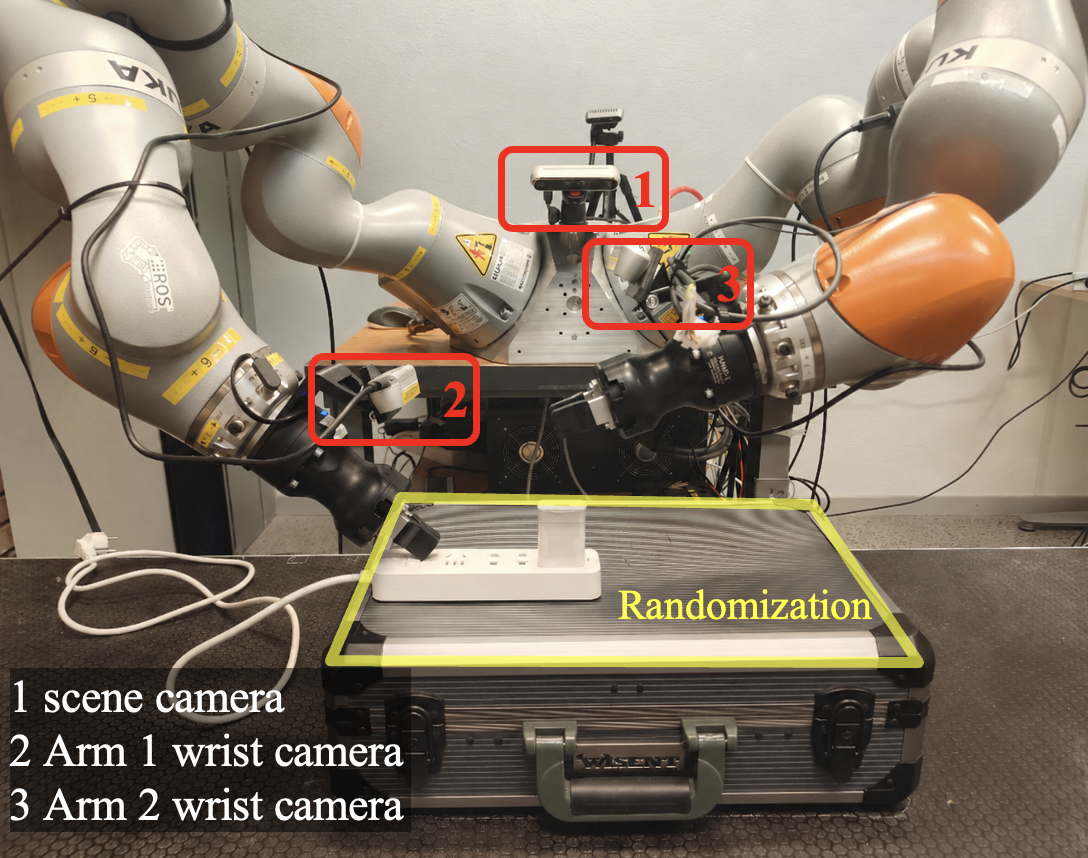}\hfill
    \includegraphics[height=0.403\textwidth]{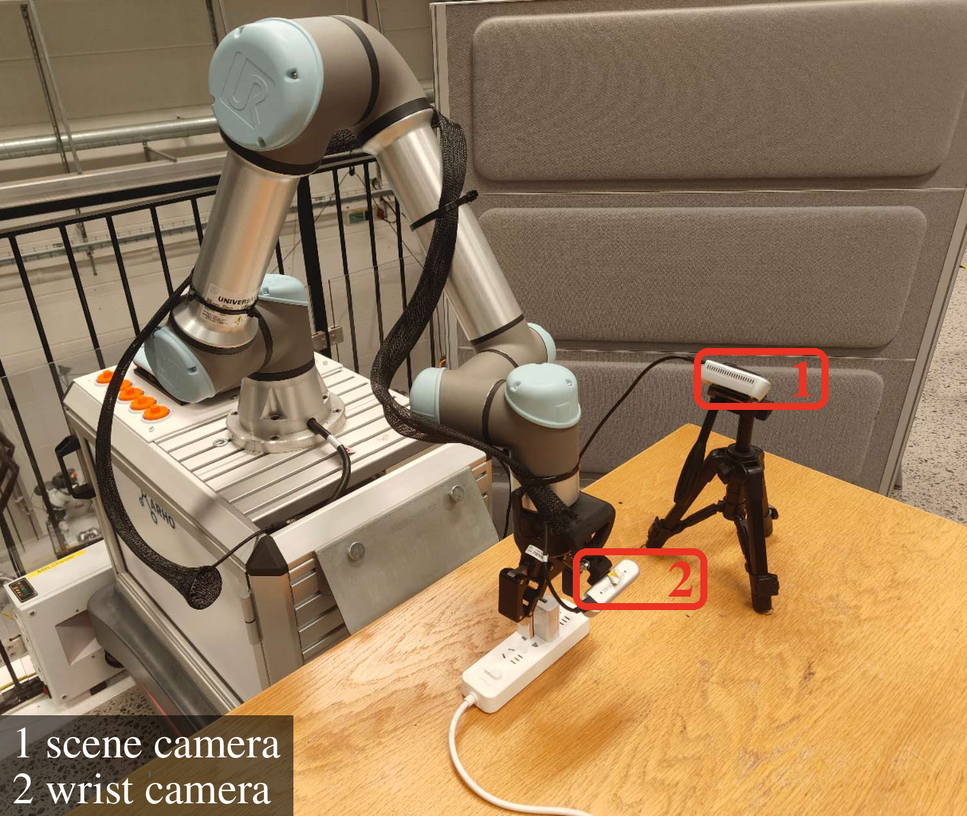}
    \caption{\textbf{Experimental setup.} Left: two KUKA LBR iiwa~7 arms with a scene camera and wrist cameras on Arm 1 and Arm 2; yellow: randomization region. Right: a UR5e with a scene camera and a wrist camera.}
    \label{fig:setup}
\end{figure*}
\begin{table*}[t]
\centering
\caption{
\textbf{\extra{} raises four-task success from 40.0\% to 85.0\% for \pifive{}, reaches 78.8--85.0\% across three VLAs, and carries over to a UR5e.}
Success over 20 trials per cell. Command-trained force-aware baselines read sensor signals (\cref{sec:setup}); every \extra{} variant reads our sensorless estimate. Shared \pifive{}: one \pifive{} trained on all four KUKA tasks, with a residual per task or one residual shared across them. --: not evaluated.
}
\label{tab:main}
\small
\setlength{\tabcolsep}{3.5pt}
\begin{tabular}{ll ccccc ccc}
\toprule
 & & \multicolumn{5}{c}{Dual-arm KUKA iiwa~7} & \multicolumn{3}{c}{UR5e} \\
\cmidrule(lr){3-7}\cmidrule(lr){8-10}
Method & Torque/Force & Plug & USB & Button & Unplug & Mean & Plug & Button & Mean \\
\midrule
\multicolumn{10}{l}{\textit{Command-trained}} \\
\pifive & -- & \sr{35}{7} & \sr{35}{7} & \sr{60}{12} & \sr{30}{6} & 40.0\% & \sr{45}{9} & \sr{40}{8} & 42.5\% \\
TA-VLA & measured & \sr{60}{12} & \sr{90}{18} & \sr{30}{6} & \sr{80}{16} & 65.0\% & \sr{60}{12} & \sr{65}{13} & 62.5\% \\
FACT (Joint) & measured & \sr{65}{13} & \sr{50}{10} & \sr{45}{9} & \sr{45}{9} & 51.3\% & -- & -- & -- \\
FACT (Wrench) & measured & \sr{55}{11} & \sr{50}{10} & \sr{40}{8} & \sr{45}{9} & 47.5\% & \sr{75}{15} & \sr{80}{16} & 77.5\% \\
\midrule
Shared \pifive{} & -- & \sr{40}{8} & \sr{40}{8} & \sr{45}{9} & \sr{55}{11} & 45.0\% & -- & -- & -- \\
\midrule
\multicolumn{10}{l}{\textit{With \extra{} (ours)}} \\
\pifive{} & estimated & \sr{75}{15} & \sr{\textbf{100}}{20} & \sr{\textbf{75}}{15} & \sr{90}{18} & \textbf{85.0\%} & \sr{80}{16} & \sr{85}{17} & 82.5\% \\
TA-VLA & estimated & \sr{75}{15} & \sr{\textbf{100}}{20} & \sr{65}{13} & \sr{\textbf{100}}{20} & \textbf{85.0\%} & \sr{\textbf{90}}{18} & \sr{75}{15} & 82.5\% \\
FACT (Joint) & estimated & \sr{\textbf{90}}{18} & \sr{85}{17} & \sr{70}{14} & \sr{75}{15} & 80.0\% & -- & -- & -- \\
FACT (Wrench) & estimated & \sr{80}{16} & \sr{95}{19} & \sr{65}{13} & \sr{75}{15} & 78.8\% & \sr{\textbf{90}}{18} & \sr{\textbf{90}}{18} & 90.0\% \\
\midrule
\multicolumn{10}{l}{\textit{Shared \pifive{}}} \\
+ per-task \extra{} & estimated & \sr{\textbf{80}}{16} & \sr{\textbf{90}}{18} & \sr{\textbf{60}}{12} & \sr{75}{15} & 76.3\% & -- & -- & -- \\
+ shared \extra{} & estimated & \sr{75}{15} & \sr{85}{17} & \sr{\textbf{60}}{12} & \sr{\textbf{90}}{18} & \textbf{77.5}\% & -- & -- & -- \\
\bottomrule
\end{tabular}
\end{table*}
\begin{table*}[t]
\centering
\caption{\textbf{Torque inputs cannot replace the contact offset in the label.}
\cmd{} labels contain the command--reach disparity; \nxt{} labels contain only reached motion, the target of the \extra{} base. Observations are identical under both labels: TA-VLA and FACT (Joint) read measured external joint torque, and FACT (Wrench) reads the flange wrench reconstructed from it.
Three single-arm tasks, 20 trials per cell. $\Delta_{\mathrm{SR}}$: change in mean success (percentage points).}
\label{tab:label}
\small
\begin{tabular}{llccccccc}
\toprule
 & & \multicolumn{2}{c}{Plug} & \multicolumn{2}{c}{USB} & \multicolumn{2}{c}{Button} & \\
\cmidrule(lr){3-4}\cmidrule(lr){5-6}\cmidrule(lr){7-8}
Policy & Torque input & \cmd & \nxt & \cmd & \nxt & \cmd & \nxt & $\Delta_{\mathrm{SR}}$ \\
\midrule
\pifive & -- & \sr{35}{7} & \sr{10}{2} & \sr{35}{7} & \sr{10}{2} & \sr{60}{12} & \sr{0}{0} & $-36.7$ \\
TA-VLA & measured & \sr{60}{12} & \sr{0}{0} & \sr{90}{18} & \sr{0}{0} & \sr{30}{6} & \sr{0}{0} & $-60.0$ \\
FACT (Joint) & measured & \sr{65}{13} & \sr{10}{2} & \sr{50}{10} & \sr{0}{0} & \sr{45}{9} & \sr{0}{0} & $-50.0$ \\
FACT (Wrench) & measured & \sr{55}{11} & \sr{5}{1} & \sr{50}{10} & \sr{10}{2} & \sr{40}{8} & \sr{0}{0} & $-43.3$ \\
\bottomrule
\end{tabular}
\end{table*}

We first evaluate \extra on three VLAs and two robots (\cref{sec:main}), and then answer three questions:
(1) how does the action label affect standard and force-aware VLAs, and can torque observations compensate for the contact offset missing from reached positions (\cref{sec:label})?
(2) can a residual restore the contact offset, and why should its base VLA be trained on reached positions rather than commands (\cref{sec:restore})?
(3) how do torque signals, including our sensorless estimate (\cref{sec:estimator}), affect the residual (\cref{sec:signal})?

\subsection{Setup}
\label{sec:setup}

\begin{figure*}[t]
\centering
\includegraphics[width=\textwidth]{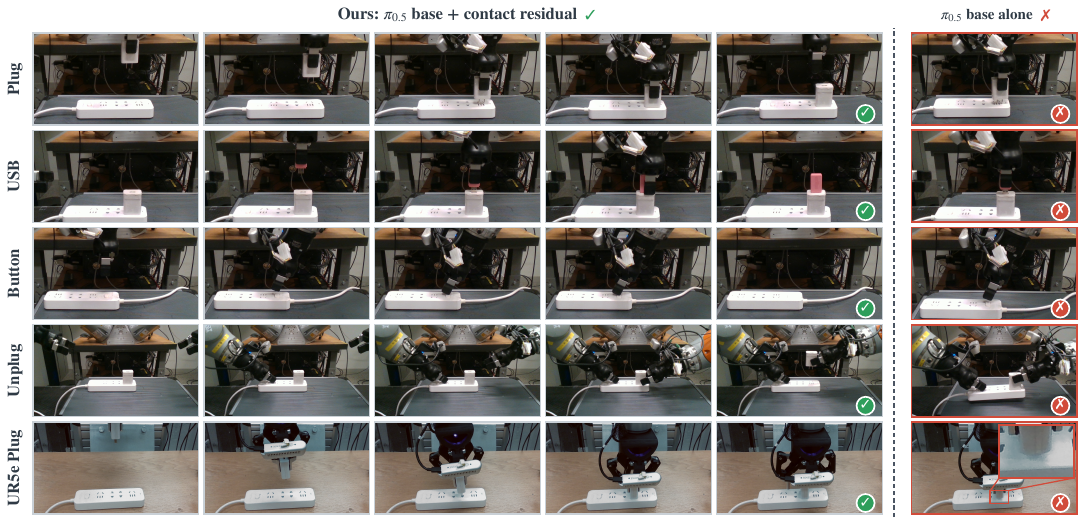}
\caption{
\textbf{Representative real-robot trials.} For each task, five frames of a successful trial of \pifive{} + \extra{} (left, in time order) and one frame of a failed trial of the same reached-position base without the residual (right), recorded by a third-person camera. The bottom row repeats Plug on a UR5e arm under joint admittance control. Without the residual, the plug rests on the socket without being seated (magnified inset).
}
\label{fig:qualitative}
\end{figure*}

\paragraph{Tasks.}
We evaluate plug insertion (\textbf{Plug}), USB insertion (\textbf{USB}), button pressing (\textbf{Button}) and bimanual socket unplugging (\textbf{Unplug}), which cover sustained insertion, a bounded press and a coordinated pull against a stabilizing arm (\cref{fig:qualitative}).
The four tasks run on two KUKA LBR iiwa~7 arms, Arm 1 and Arm 2, with Robotiq Hand-E grippers (\cref{fig:setup}); the single-arm tasks use Arm 1, and in Unplug, Arm 2 holds the power strip while Arm 1 pulls the plug.
To test transfer across robots, we repeat \textbf{Plug} and \textbf{Button} on a UR5e with a gripper, which runs joint-space admittance control and has no joint torque sensors.
A trial succeeds on full insertion (Plug, USB), button actuation (Button) or separation of the plug from the power strip (Unplug).

\paragraph{Protocol.}
Each task has 60 demonstrations on each robot, collected with the Quest2ROS2 framework~\cite{li2026quest2ros2}.
Every trial starts from the same arm configuration, with the target object placed at random within a $30\times20$\,cm region, the same range as in the demonstrations.
Policies receive the scene camera and the wrist camera of each arm, a task instruction and the robot state.
They predict $H=50$-step chunks of joint positions and execute the first 10 at 15\,Hz on a compliant controller with joint stiffness $K = 1000$\,Nm/rad.
Each policy--task cell has 20 trials from one training seed.

\paragraph{Policies.}
The command-trained baselines are \pifive~\cite{intelligence2025pi05}, TA-VLA~\cite{zhang2025tavla} and FACT~\cite{paresmorlans2026fact}, the latter two reimplemented by us. 
TA-VLA keeps its released \pizero{} backbone; the others build on \pifive{}, and all are fine-tuned per task with LoRA.
TA-VLA reads the motor current on the UR5e, as in its original setting, and external joint torque from the joint torque sensors on the KUKA.
FACT (Wrench) reads a wrist wrench as in the original FACT: directly from the UR5e's wrist sensor, and reconstructed from external joint torque on the KUKA, which has no wrist sensor (\suppref{sec:suppl_training}{D}). 
On the KUKA we also evaluate FACT (Joint), which reads the measured external joint torque directly.

Whenever a VLA is combined with \extra{}, its command-trained policy is replaced by the same VLA trained on reached positions plus a contact residual.
Every torque input it uses, including those of the TA-VLA and FACT bases, comes from our sensorless estimate (\cref{sec:estimator}).
For sharing across tasks, one \pifive{} is fully fine-tuned on all four KUKA tasks and selects the task from the instruction; on it, we train one residual per task or one for all tasks, which covers both KUKA arms and takes a one-hot task input (\suppref{sec:suppl_shared}{E}).

\subsection{Main results}
\label{sec:main}
\begin{table*}[t]
\centering
\caption{\textbf{The residual needs a base trained on reached positions.}
(a) Reached-position (\nxt) VLA alone and with the contact residual, the \extra{} systems of \cref{tab:main}.
(b) The same residual on a command-trained (\cmd) VLA; in both cases the residual target is the demonstrated command minus the base prediction. All torque inputs here, including those of the VLA bases, are our sensorless estimate, whereas the \cmd{} baselines of \cref{tab:label} read measured torque. 20 trials per cell; Mean averages the three tasks.}
\label{tab:residual}
\footnotesize
\setlength{\tabcolsep}{3pt}
\begin{tabular}{l cccc cccc cccc}
\toprule
 & \multicolumn{4}{c}{(a) \nxt, no residual} & \multicolumn{4}{c}{(a) \nxt{} + residual (\extra)} & \multicolumn{4}{c}{(b) \cmd + residual} \\
\cmidrule(lr){2-5}\cmidrule(lr){6-9}\cmidrule(lr){10-13}
VLA & Plug & USB & Button & Mean & Plug & USB & Button & Mean & Plug & USB & Button & Mean \\
\midrule
\pifive & \sr{10}{2} & \sr{10}{2} & \sr{0}{0} & 6.7\% & \sr{75}{15} & \sr{\textbf{100}}{20} & \sr{\textbf{75}}{15} & \textbf{83.3\%} & \sr{55}{11} & \sr{25}{5} & \sr{55}{11} & 45.0\% \\
TA-VLA & \sr{5}{1} & \sr{10}{2} & \sr{0}{0} & 5.0\% & \sr{75}{15} & \sr{\textbf{100}}{20} & \sr{65}{13} & 80.0\% & \sr{55}{11} & \sr{90}{18} & \sr{35}{7} & 60.0\% \\
FACT (Joint) & \sr{10}{2} & \sr{10}{2} & \sr{0}{0} & 6.7\% & \sr{\textbf{90}}{18} & \sr{85}{17} & \sr{70}{14} & 81.7\% & \sr{60}{12} & \sr{60}{12} & \sr{55}{11} & 58.3\% \\
FACT (Wrench) & \sr{5}{1} & \sr{10}{2} & \sr{0}{0} & 5.0\% & \sr{80}{16} & \sr{95}{19} & \sr{65}{13} & 80.0\% & \sr{55}{11} & \sr{65}{13} & \sr{50}{10} & 56.7\% \\
\bottomrule
\end{tabular}
\end{table*}

As shown in \cref{tab:main}, \extra{} improves every VLA it is added to. Averaged over the four tasks on KUKA, success increases from 40.0\% to 85.0\% for \pifive, from 65.0\% to 85.0\% for TA-VLA, from 51.3\% to 80.0\% for FACT (Joint), and from 47.5\% to 78.8\% for FACT (Wrench). The gain holds across VLA backbones and torque representations.

The gain also carries over to a second robot with a different compliant controller. On the UR5e, \extra{} raises mean success over Plug and Button from 42.5\% to 82.5\% for \pifive{}, from 62.5\% to 82.5\% for TA-VLA and from 77.5\% to 90.0\% for FACT (Wrench), the strongest command-trained baseline on this robot.

One \pifive{} can also serve all four KUKA tasks.
With a residual per task it reaches 76.3\%, whereas the shared \pifive{} trained on commands reaches only 45.0\%.
A single residual shared across all four tasks does slightly better,
reaching 77.5\% and showing that \extra{} handles contact across tasks.

These gains combine the three parts of \extra{}: reached-position labels, the contact residual and the sensorless torque estimate. \Cref{sec:label,sec:restore,sec:signal} examine each part in turn on the KUKA.
\subsection{Contact offset is fundamental}
\label{sec:label}
On the three single-arm tasks, we train each VLA on commanded positions (\cmd) or reached positions (\nxt) with identical observations; only the former contains the command--reach disparity.
Under both labels, TA-VLA and FACT (Joint) read measured external joint torque, and FACT (Wrench) reads the flange wrench reconstructed from it.
Across the twelve policy--task cells of \cref{tab:label}, success falls from 123/240 (51.3\%) with command labels to 9/240 (3.8\%) with reached-position labels, a drop of 36.7, 60.0, 50.0 and 43.3 points for \pifive{}, TA-VLA, FACT (Joint) and FACT (Wrench).
The three torque-aware policies succeed in only 5/180 trials (2.8\%) with reached-position labels: a torque input does not let a policy recover a contact offset that its label no longer contains.

Command labels keep the contact offset but entangle it with motion, reaching only 40.0--65.0\% (\cref{tab:main}); reached-position labels learn clean motion but rarely complete the contact.
\extra{} assigns the two to separate models, the VLA for reached motion and the residual for the contact offset, and \cref{sec:restore} tests whether the residual restores it.

\subsection{The residual learns the contact offset}
\label{sec:restore}
To measure how much demonstrated contact force a policy reproduces, we use the \emph{contact-force recovery} (CFR): the fraction of the contact offset recorded in the demonstrations, and thus of the contact torque it encodes (\cref{eq:disp_torque}), that the policy's commands recover on frames in contact (\suppref{sec:suppl_training}{D}).
$\mathrm{CFR}=1$ recovers the full offset and $\mathrm{CFR}=0$ none of it.

Base models trained on reached positions reach the target but rarely complete the contact (\cref{fig:qualitative}, \cref{tab:residual}a).
Adding the contact residual restores the offset: offline, CFR rises from nearly zero to about 0.9 on the three single-arm tasks, and success rises to 80--83\% for every VLA.

The reached-position base model matters: the same residual on command-trained base models is less successful for every VLA, 55.0\% against 81.3\% overall (\cref{tab:residual}b).
A command-trained \pifive{} already fits the offset on its training demonstrations (CFR 0.89--0.97), leaving its residual little to learn, but this fit does not transfer: on two held-out USB demonstrations, it keeps a CFR of 0.54, or 0.69 with the residual, against 0.77--0.86 for the reached-position base with residual.
Assigning the offset explicitly to the residual thus improves its recovery on unseen demonstrations.

\subsection{Sensorless external torque is sufficient}
\label{sec:signal}

\paragraph{Torque signal ablation.}
On the same reached-position \pifive{} base model, we condition the residual on three signals (\cref{tab:torque_ablation}): the raw joint torque reported by the KUKA joint torque sensors, the external torque computed by the KUKA controller from those sensors, and our sensorless estimate (\cref{sec:estimator}). 
Raw joint torque reaches 58.3\%, because gravity, inertia and friction dominate it and mask the contact component.
Both external-torque signals isolate that component and perform alike, 78.3\% (47/60) with the sensor and 83.3\% (50/60) with our estimate: the residual needs external torque, not a torque sensor.

\paragraph{Choice of estimator.}
To choose the estimator, we also fit two learned estimators, NEXT~\cite{oh2026factr2} and LETS~\cite{guo2026lets} (our reimplementation), on the same 12.5 minutes of contact-free motion and evaluate all three on held-out demonstrations.
All three track the sensor-based external torque during contact at the right scale.
With this little identification data, the observer gives the quietest signal in free motion, 0.26\,Nm RMS on joints A1--A4 against 0.55 and 0.95\,Nm, with no false contact detections, which helps the residual tell contact from motion; we therefore use it in \extra{}.
Further evaluations are in \suppref{sec:suppl_estimator}{A}.

\begin{table}[t]
\centering
\caption{\textbf{The residual needs external torque, not a torque sensor.}
Success of \pifive{} + residual on the three single-arm tasks (20 trials each) with different torque inputs; the base model is the same reached-position \pifive{}.}
\label{tab:torque_ablation}
\footnotesize
\setlength{\tabcolsep}{2pt}
\begin{tabular}{lcccc}
\toprule
Torque input & Plug & USB & Button & Mean \\
\midrule
Raw joint torque (sensor) & \sr{60}{12} & \sr{65}{13} & \sr{50}{10} & 58.3\% \\
External torque (sensor) & \sr{75}{15} & \sr{85}{17} & \sr{75}{15} & 78.3\% \\
External torque (ours) & \sr{75}{15} & \sr{100}{20} & \sr{75}{15} & \textbf{83.3\%} \\
\bottomrule
\end{tabular}
\end{table}

\section{Conclusion}
\label{sec:conclusion}

On a compliant position-controlled arm, demonstrated commands carry a contact offset that reached positions lack.
\extra{} uses this split: the VLA learns reached motion from vision and language, and a lightweight residual recovers the offset from external torque.
On four tasks on a KUKA iiwa, \extra{} raises \pifive{} from 40.0\% to 85.0\% and brings every VLA we tested to 78.8--85.0\%; a single \pifive{} base with a single residual for all four tasks still reaches 77.5\%.
The gains carry over to a UR5e under admittance control, where \extra{} raises \pifive{} from 42.5\% to 82.5\% and brings every VLA we tested to 82.5--90.0\% on Plug and Button, without any joint torque sensor.

Our ablations on the KUKA (\cref{sec:label,sec:restore,sec:signal}) show why the split works: the offset must stay in the label, as torque-aware VLAs trained on reached positions succeed in only 2.8\% of trials; the residual needs a reached-position base (81.3\% against 55.0\% on command-trained bases); and our sensorless estimate of external torque serves it as well as the arm's torque sensors (83.3\% vs.\ 78.3\%).
Since the residual has 1.02\,M parameters and trains in about four minutes on one GPU, \extra{} can equip any compliant position-controlled arm that logs commands and reached positions.

\paragraph{Limitations and future work.}
The shared residual reads the task as a one-hot input, so it is limited to its training tasks; we have not tested it on unseen ones.
Conditioning it on the instruction instead is a natural next step toward new tasks.
Another is to train one residual across robots with different kinematics and compliant controllers, such as our KUKA iiwa and UR5e.
Finally, the base VLA and residual are trained in two stages; training them jointly, each on its own target, could make \extra{} easier to scale to many tasks.

\section*{Acknowledgments}
This research is funded by the Excellence Center at Link\"oping--Lund in Information Technology (ELLIIT) and the Wallenberg AI, Autonomous Systems and Software Program (WASP).
Computational resources were provided on the Berzelius system funded by the Knut and Alice Wallenberg Foundation and operated by NAISS.

{
    \small
    \bibliographystyle{ieeenat_fullname}
    \bibliography{main}
}

\ifsupp
\clearpage
\maketitlesupplementary
\appendix
\crefalias{section}{appendix}\crefalias{subsection}{appendix}  %
\counterwithin{table}{section}
\counterwithin{figure}{section}
\counterwithin{equation}{section}

\noindent
This supplement gives the evidence and details behind the main paper.
Appendix~\ref{sec:suppl_estimator} compares our observer with learned estimators on both robots (\mainref{sec:signal}{Sec.~4.5}).
Appendix~\ref{sec:suppl_disparity} shows on the demonstrations that the command--reach disparity follows the controller stiffness, \mainref{eq:disp_torque}{Eq.~(4)}, under both impedance and admittance control. 
Appendix~\ref{sec:suppl_residual} analyzes how the residual recovers the contact offset (\mainref{sec:restore}{Sec.~4.4}).
Appendix~\ref{sec:suppl_training} gives implementation and evaluation details, and Appendix~\ref{sec:suppl_shared} describes the shared base and residual of \mainref{tab:main}{Table~1}.

\section{Evaluation of external-torque estimation}
\label{sec:suppl_estimator}
We compare our observer with two learned estimators, NEXT~\cite{oh2026factr2} and LETS~\cite{guo2026lets}, on both robots, as introduced in \mainref{sec:signal}{Sec.~4.5}: how quietly each stays in free motion, how closely it tracks the reference in contact, and whether it does so at the correct scale.

\paragraph{Inputs and references.}
On both robots, our observer reads only joint motion and an actuator signal and is identified from a short contact-free recording.
On the iiwa, the actuator signal is the joint controller’s torque command, the recording lasts 12.5 minutes, and the evaluation reference is the sensor-based external joint torque.
The UR5e has no joint torque sensors: the observer reads measured motor current, identified from 10.3 minutes, and the reference is the wrist force/torque reading mapped to joint torque, $J(q)^{\top}w$, where $J(q)$ is the flange Jacobian and $w$ the measured wrench.

\paragraph{Data and metrics.}
On each robot, our observer, NEXT and LETS are fitted on the same contact-free recording: our observer identifies its dynamic parameters from it, and NEXT and LETS are trained on it. All three are evaluated on held-out task demonstrations at 100\,Hz: on the iiwa, the 60 Plug, 60 Button and 60 USB policy demonstrations and 43 further USB recordings (223 in total); on the UR5e, 60 Plug and 60 Button demonstrations.

We judge an estimator by two properties the residual relies on: it should stay near zero in free motion and match the reference in contact.
Summary metrics use the proximal joints, A1--A4 on the iiwa and J1--J3 on the UR5e, which carry most of the contact torque; distal joints are reported per joint only.
Tared by its median over $t\in[1,2)$\,s, the reference splits each demonstration into contact and contact-free samples: contact starts when its proximal-joint norm exceeds 3\,Nm and ends when it falls below 2\,Nm, and contact-free samples lie more than 1\,s from any contact and from the recording start.
We report four metrics:
\begin{itemize}
  \item \textbf{Contact-free RMS}: residual torque in free motion, per joint, after removing the joint's global median.
  \item \textbf{False contact}: fraction of contact-free samples whose estimated proximal-joint norm exceeds 3\,Nm.
  \item \textbf{Corr.}: Pearson correlation with the reference over contact samples, pooled over the proximal joints and demonstrations after removing per-demonstration, per-joint means.
  \item \textbf{Gain}: per-joint least-squares slope (with intercept) of the estimate on the reference over contact samples; 1 means the correct scale.
\end{itemize}
Each estimate’s Gain is computed against the reference passed through the same filter as that estimate (a 40\,ms first-order low-pass for our observer), so that both signals share the same delay.
\cref{tab:estimator} summarizes the four metrics on the proximal joints for both robots; \cref{tab:suppl_nc,tab:suppl_gain} give per-joint values.

On the UR5e, motor current is not calibrated in Nm. NEXT and LETS (without its rigid-body term in Nm) therefore predict current from joint motion. Our observer identifies the current-to-torque gains jointly with its dynamic parameters, which fixes them only up to a common scale. To report Nm, we multiply each estimate by a single factor that sets its zero-intercept slope on the reference, pooled over the J1--J3 contact samples of these demonstrations, to one. Note that at deployment, the \extra residual standardizes its torque input, which cancels any common scale.
\begin{table}[!h]
\centering
\caption{\textbf{Our observer is the most accurate estimator on both robots.}
Metrics use the proximal joints (A1--A4 on the iiwa, J1--J3 on the UR5e); RMS is in Nm and averaged over these joints, and FPR is the false-contact rate. Corr.\ and Gain are computed against the sensor-based reference; UR5e estimates are mapped to Nm as described in \cref{sec:suppl_estimator}. Sensor ref.\ gives the reference’s own contact-free RMS and FPR for comparison. Per-joint values follow.}
\label{tab:estimator}
\footnotesize
\setlength{\tabcolsep}{3pt}
\begin{tabular}{llcccc}
\toprule
Robot & Estimator & RMS & FPR & Corr. & Gain \\
\midrule
iiwa & NEXT & 0.95 & 9.7\% & 0.968 & 1.01--1.08 \\
 & LETS & 0.55 & 0.5\% & 0.962 & 1.02--1.04 \\
 & Ours (observer) & \textbf{0.26} & \textbf{0\%} & \textbf{0.995} & 0.95--1.01 \\
 & Sensor ref. & 0.40 & 0\% & 1 & 1 \\
\midrule
UR5e & NEXT & 4.30 & 87.4\% & 0.637 & 0.65--1.24 \\
 & LETS & 7.43 & 98.6\% & 0.413 & 0.44--1.47 \\
 & Ours (observer) & \textbf{1.86} & \textbf{39.8\%} & \textbf{0.838} & 0.80--1.10 \\
 & Sensor ref. & 0.50 & 0.04\% & 1 & 1 \\
\bottomrule
\end{tabular}
\end{table}

\begin{table}[t]
\centering
\caption{\textbf{Our observer has the lowest contact-free torque on every joint of both robots.} Per-joint contact-free RMS in Nm, and false-contact rate (FPR) from the proximal-joint norm.}
\label{tab:suppl_nc}
\footnotesize
\setlength{\tabcolsep}{2.2pt}
\begin{tabular}{llcccccccc}
\toprule
Robot & Joint & 1 & 2 & 3 & 4 & 5 & 6 & 7 & FPR \\
\midrule
iiwa & NEXT & 0.98 & 1.44 & 0.76 & 0.62 & 0.53 & 0.42 & 0.31 & 9.7\% \\
 & LETS & 0.50 & 0.74 & 0.47 & 0.48 & 0.43 & 0.39 & 0.30 & 0.5\% \\
 & Ours (observer) & 0.23 & 0.34 & 0.24 & 0.24 & 0.31 & 0.20 & 0.14 & 0\% \\
 & Sensor ref. & 0.32 & 0.48 & 0.40 & 0.40 & 0.56 & 0.31 & 0.25 & 0\% \\
\midrule
UR5e & NEXT & 3.75 & 5.22 & 3.94 & 1.52 & 1.32 & 1.28 & -- & 87.4\% \\
 & LETS & 6.74 & 8.63 & 6.93 & 2.58 & 2.29 & 2.30 & -- & 98.6\% \\
 & Ours (observer) & 2.72 & 1.43 & 1.43 & 0.51 & 0.62 & 0.58 & -- & 39.8\% \\
 & Sensor ref. & 0.68 & 0.32 & 0.50 & 0.15 & 0.12 & 0.10 & -- & 0.04\% \\
\bottomrule
\end{tabular}
\end{table}

\begin{table}[t]
\centering
\caption{\textbf{Contact-reference agreement.} Per-joint Gain (with intercept) against the sensor-based reference over contact samples; 1 is the correct scale. On the UR5e, the Nm factor fixes only the pooled zero-intercept slope over J1--J3, so per-joint Gains show each joint’s relative scale.}
\label{tab:suppl_gain}
\footnotesize
\setlength{\tabcolsep}{3pt}
\begin{tabular}{llccccccc}
\toprule
Robot & Joint & 1 & 2 & 3 & 4 & 5 & 6 & 7 \\
\midrule
iiwa & NEXT & 1.01 & 1.08 & 1.05 & 1.01 & 0.77 & 0.95 & 0.57 \\
 & LETS & 1.02 & 1.03 & 1.03 & 1.04 & 0.77 & 0.93 & 0.61 \\
 & Ours (observer) & 0.99 & 0.99 & 0.95 & 1.01 & 0.67 & 0.86 & 0.50 \\
\midrule
UR5e & NEXT & 0.65 & 1.24 & 0.80 & 1.68 & 1.63 & 3.48 & -- \\
 & LETS & 0.44 & 1.47 & 0.57 & 2.33 & 2.24 & 6.96 & -- \\
 & Ours (observer) & 1.10 & 0.80 & 0.87 & 1.68 & 1.67 & 1.80 & -- \\
\bottomrule
\end{tabular}
\end{table}

\begin{figure*}[t]
\centering
\includegraphics[width=\textwidth]{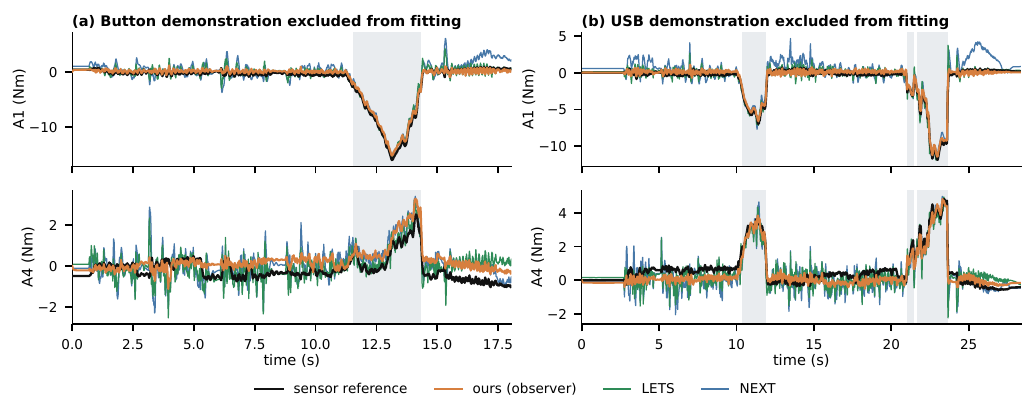}
\caption{\textbf{Our observer tracks contact and stays quiet in free motion.} External-torque estimates at joints A1 (top) and A4 (bottom) on one Button (a) and one USB (b) iiwa demonstration excluded from fitting; grey marks contact under the reference mask. NEXT and LETS show spikes and drift in free motion.}
\label{fig:suppl_estimator}
\end{figure*}

\paragraph{Results.}
On the iiwa, our observer has the lowest contact-free RMS, 0.26\,Nm against 0.95 for NEXT and 0.55 for LETS; it raises no false contacts and reaches the highest contact correlation, 0.995 (\cref{tab:estimator}). Its proximal Gains span 0.95--1.01, so the residual receives a quiet signal in free motion and a correctly scaled one in contact. \cref{fig:suppl_estimator} shows the reference and the three estimates on two evaluation demonstrations.

On the UR5e, our observer is again the most accurate on every metric: contact-free RMS of 1.86\,Nm against 4.30 and 7.43, false contacts on 39.8\% of free-motion samples against 87.4\% and 98.6\%, and contact correlation of 0.84 against 0.64 and 0.41. 
To check that the choice of factor does not drive this comparison, we also scale each estimate by regressing the reference on it: our observer remains best, with contact-free RMS of 1.50\,Nm against 2.48 and 2.19 and false contacts on 27.7\% of free-motion samples against 60.3\% and 56.2\%.

\section{Command--reach disparity and external torque}
\label{sec:suppl_disparity}
\begin{figure*}[t]
\centering
\includegraphics[width=\textwidth]{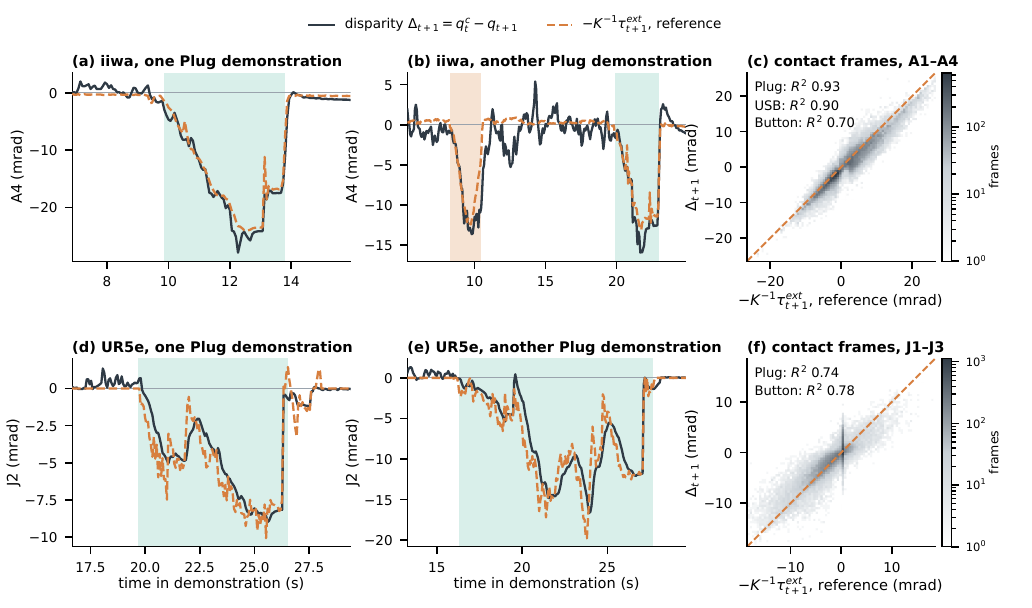}
\caption{\textbf{The command--reach disparity follows $-K^{-1}\tau^{ext}$ on both robots.} (a, b, d, e) Two Plug demonstrations each on the iiwa (joint A4) and the UR5e (joint J2), at the 15\,Hz policy frames from 3\,s before the first contact: the disparity $\Delta_{t+1}$ and the prediction $-K^{-1}\tau^{ext}_{t+1}$ from the reference; shading marks sustained contact, teal for the attempt that completes the task and orange for an earlier failed attempt. Outside contact, where the external torque is zero, the remaining disparity is the command's motion over one frame, $q^c_t-q^c_{t+1}$ (\mainref{eq:split}{Eq.~(2)}). (c, f) All contact frames of the three iiwa and two UR5e tasks against the prediction; dashed: identity. On the UR5e, the reference is zero inside a small deadband, which gives the vertical band at zero.}
\label{fig:suppl_disparity}
\end{figure*}
In contact, the command--reach disparity encodes the external torque through the controller stiffness, $\Delta_{t+1}\simeq-K^{-1}\tau^{ext}$ (\mainref{eq:disp_torque}{Eq.~(4)}), and the contact offset that reached-position labels drop therefore carries the contact force. We test this relation on the demonstrations of both robots: why it holds under impedance and admittance control, and how closely each step of its derivation holds in the data.

\paragraph{Why it holds under both controllers.}
Both robots realize the restoring torque $f(e)=Ke$ in \mainref{eq:force}{Eq.~(3)} with a joint stiffness of $K=1000$\,Nm/rad: the iiwa through joint impedance control, and the UR5e through joint admittance control, which offsets the servo target from $q^c$ by $\xi$ with $D\dot\xi+K\xi=\tau^{ext}$ for a joint damping $D$. In quasi-static contact, $\xi$ settles to $K^{-1}\tau^{ext}$ and the arm tracks $q^c+\xi$ closely, so $e\approx-\xi\simeq-K^{-1}\tau^{ext}$, as on the iiwa.

\paragraph{Data and metrics.}
We use the 15\,Hz policy frames of the three iiwa and two UR5e policy datasets. On the iiwa, the reference is the sensor-based external joint torque, tared per episode by the median of its first fifteen frames, and a contact frame has a tared A1--A4 norm above 3\,Nm at $t{+}1$. On the UR5e, the reference is the wrist force/torque reading mapped to joint torque, $J(q)^{\top}w$ (Appendix~\ref{sec:suppl_estimator}), and a contact frame has a wrist force above 4\,N at $t{+}1$. Below, $\tau^{ext}$ denotes this reference on both robots. Statistics pool the proximal joints over contact frames:
\begin{itemize}
  \item \textbf{Var.\ ratio}: whether the controller deflection carries the disparity, $\Delta_{t+1}\approx e_{t+1}$ in \mainref{eq:split}{Eq.~(2)}, as $\sum_j\operatorname{Var}(e_{t+1,j})/\sum_j\operatorname{Var}(\Delta_{t+1,j})$.
  \item $\boldsymbol{R^2_{\mathrm{fit}}(e)}$: whether the deflection is linear in the external torque, \mainref{eq:force}{Eq.~(3)}, as the pooled centered $R^2$ of per-joint linear fits of $e_t$ on $\tau^{ext}_t$.
  \item $\boldsymbol{R^2(\Delta)}$: whether the full prediction $\Delta_{t+1}\simeq-K^{-1}\tau^{ext}_{t+1}$ of \mainref{eq:disp_torque}{Eq.~(4)} holds with the controller stiffness and no fitted scale, as $1-\sum\|\Delta_{t+1}+K^{-1}\tau^{ext}_{t+1}\|^2/\sum\|\Delta_{t+1}\|^2$, without centering.
\end{itemize}

\begin{table}[t]
\centering
\caption{\textbf{The stiffness prediction explains most of the disparity in contact.} Contact statistics pooled over the proximal joints; the prediction uses the controller stiffness directly, without fitting its scale; 1 is a perfect match.}
\label{tab:suppl_disparity}
\footnotesize
\setlength{\tabcolsep}{4pt}
\begin{tabular}{llrrrr}
\toprule
Robot & Task & Frames & Var.\ ratio & $R^2(\Delta)$ & $R^2_{\mathrm{fit}}(e)$ \\
\midrule
iiwa & Plug & 3{,}753 & 0.93 & 0.93 & 0.96 \\
 & USB & 4{,}048 & 0.88 & 0.90 & 0.96 \\
 & Button & 1{,}600 & 0.67 & 0.70 & 0.96 \\
\midrule
UR5e & Plug & 7{,}991 & 0.82 & 0.74 & 0.75 \\
 & Button & 3{,}243 & 0.77 & 0.78 & 0.78 \\
\bottomrule
\end{tabular}
\end{table}
\begingroup\renewcommand{\thetable}{C.1}
\begin{table*}[t]
\centering
\caption{\textbf{The residual restores the contact offset that the reached-position base leaves out.} Teacher-forced contact-command error (err, RMS mrad) and CFR on A1--A4 over the first ten predicted steps in contact. Held out: two USB demonstrations (9, 42) excluded from the training of every model, and 43 USB and 46 Plug recordings that no model was trained on. One residual seed. $^\dagger$The 20\% of base-training episodes held out from residual training, so the \cmd rows are in-sample there.}
\label{tab:mechanism}
\footnotesize
\setlength{\tabcolsep}{3.5pt}
\begin{tabular}{l cc cc cc cc cc cc}
\toprule
 & \multicolumn{6}{c}{Held out} & \multicolumn{6}{c}{Validation episodes$^\dagger$} \\
\cmidrule(lr){2-7}\cmidrule(lr){8-13}
 & \multicolumn{2}{c}{USB 9, 42} & \multicolumn{2}{c}{USB, 43 rec.} & \multicolumn{2}{c}{Plug, 46 rec.} & \multicolumn{2}{c}{Plug} & \multicolumn{2}{c}{USB} & \multicolumn{2}{c}{Button} \\
\cmidrule(lr){2-3}\cmidrule(lr){4-5}\cmidrule(lr){6-7}\cmidrule(lr){8-9}\cmidrule(lr){10-11}\cmidrule(lr){12-13}
Model & err & CFR & err & CFR & err & CFR & err & CFR & err & CFR & err & CFR \\
\midrule
\pifive \nxt & 9.63 & $-0.09$ & 7.37 & 0.00 & 9.74 & 0.01 & 8.84 & 0.01 & 6.41 & 0.00 & 6.60 & 0.03 \\
\quad + res.\ (\extra) & 5.35 & 0.86 & 5.78 & 0.81 & 5.38 & 1.02 & 2.12 & 0.94 & 2.59 & 0.90 & 2.82 & 0.87 \\
\midrule
\pifive \cmd & 6.55 & 0.54 & 5.77 & 0.58 & 6.48 & 0.71 & 1.74 & 0.97 & 1.97 & 0.89 & 1.88 & 0.95 \\
\quad + res. & 6.11 & 0.69 & 5.96 & 0.67 & 6.44 & 0.75 & 1.66 & 1.00 & 1.78 & 0.97 & 1.85 & 0.98 \\
\bottomrule
\end{tabular}
\end{table*}

\endgroup

\paragraph{Results.}
On the iiwa, the stiffness prediction explains 93\% and 90\% of the disparity on Plug and USB with no fitted scale (\cref{tab:suppl_disparity,fig:suppl_disparity}). Each step of the derivation holds on its own: the controller deflection carries the disparity (Var.\ ratio 0.88--0.93, \mainref{eq:split}{Eq.~(2)}), and it is linear in the external torque on all three iiwa tasks ($R^2_{\mathrm{fit}}(e)=0.96$, \mainref{eq:force}{Eq.~(3)}). On Button the prediction explains 70\%: the command keeps moving during the press and carries more of the disparity (Var.\ ratio 0.67), while the deflection follows the torque as closely as on the other tasks. Under admittance control on the UR5e, the prediction explains 74--78\%; the admittance offset $\xi$ follows the torque with a lag, and part of each contact is therefore not quasi-static.

\section{Analysis of the contact residual}
\label{sec:suppl_residual}
\setcounter{table}{1}%
We examine the contact residual of \mainref{sec:restore}{Sec.~4.4} from three angles: how much of the demonstrated contact offset it recovers, including on held-out recordings, what its torque input contributes, and what its output contains.

\paragraph{Contact-offset recovery.}
We predict commands offline from recorded observations (teacher forcing) and report, on A1--A4 over the first ten predicted steps in contact, the contact-command error (RMS error of the predicted commands) and the contact-force recovery (CFR, \cref{eq:cfr}), the fraction of the demonstrated offset the command reproduces (\cref{tab:mechanism}). 
On the validation episodes, the 20\% of base-training episodes held out from residual training, CFR rises from 0.00--0.03 for the reached-position \pifive to 0.87--0.94 with its residual, the values in \mainref{sec:restore}{Sec.~4.4}, close to the 0.89--0.97 of the command-trained \pifive{}, which learned the offset from these same episodes.
On data held out from all training, the residual keeps this recovery and the command-trained \pifive{} does not: on the two USB demonstrations reported in \mainref{sec:restore}{Sec.~4.4}, CFR with the residual is 0.77--0.86 over three residual seeds, against 0.54 for the command-trained \pifive{}, or 0.69 with its residual; on 89 further recordings (43 USB, 46 Plug), it is 0.81 and 1.02, against 0.58 and 0.71. The offset that the command-trained \pifive{} fits from its labels does not transfer, whereas the residual reads it from the external torque.

\paragraph{Torque input.}
Without torque input, the residual must infer the offset from the state and the plan alone. On the validation episodes, its contact-command error then rises from 2.17--2.76 to 3.23--3.66\,mrad and its CFR falls from 0.88--0.94 to 0.72--0.84 (\cref{tab:suppl_inputs}, means over three residual seeds); on the robot, it succeeds in 8 of 20 Plug trials, against 15 with torque and 2 for the base alone.
The torque need not come from a sensor: the residual reading our estimate matches one reading the sensor-based external torque, with contact-command errors within 0.02\,mrad and CFR 0.88--0.94 against 0.90--0.93.

\begin{table}[t]
\centering
\caption{\textbf{The residual needs torque input, and our estimate serves as well as the sensor-based external torque.} Residuals on the same reached-position \pifive{} base with different torque inputs, on the validation episodes; metrics as in \cref{tab:mechanism}, mean over three residual seeds. Base only: the base without residual. Our estimate and Sensor $\tau^{ext}$: external torque from our observer and from the KUKA controller's joint torque sensors. No torque: the residual reads no torque input.}
\label{tab:suppl_inputs}
\footnotesize
\setlength{\tabcolsep}{3pt}
\begin{tabular}{l cc cc cc}
\toprule
 & \multicolumn{2}{c}{Plug} & \multicolumn{2}{c}{USB} & \multicolumn{2}{c}{Button} \\
\cmidrule(lr){2-3}\cmidrule(lr){4-5}\cmidrule(lr){6-7}
Residual input & err & CFR & err & CFR & err & CFR \\
\midrule
Base only & 8.84 & 0.01 & 6.41 & 0.00 & 6.60 & 0.03 \\
Our estimate & 2.17 & 0.94 & 2.63 & 0.88 & 2.76 & 0.90 \\
Sensor $\tau^{ext}$ & 2.15 & 0.91 & 2.65 & 0.93 & 2.74 & 0.90 \\
No torque & 3.66 & 0.84 & 3.66 & 0.72 & 3.23 & 0.81 \\
\bottomrule
\end{tabular}
\end{table}

\begin{table}[t]
\centering
\caption{\textbf{Across VLAs, the residual output follows the contact offset.} The 89 held-out recordings in \cref{tab:mechanism}, with its metrics; residuals of one seed on each VLA's reached-position base, reading our estimate unless stated. CFR of the base alone and with the residual; fit $\hat\delta\approx\alpha\Delta+\beta m$ of the residual output, where $m$ is the base's motion-prediction error, with $R^2_\Delta$ and $R^2_m$ when each term is fitted alone.}
\label{tab:suppl_decomp}
\footnotesize
\setlength{\tabcolsep}{2.5pt}
\begin{tabular}{l cc cccc}
\toprule
 & \multicolumn{2}{c}{CFR} & & & & \\
\cmidrule(lr){2-3}
VLA & base & + res. & $\alpha$ & $\beta$ & $R^2_\Delta$ & $R^2_m$ \\
\midrule
\multicolumn{7}{l}{\textit{USB, 43 recordings}} \\
\pifive & 0.00 & 0.81 & 0.81 & 0.11 & 0.69 & 0.03 \\
\quad sensor $\tau^{ext}$ & 0.00 & 0.82 & 0.82 & 0.11 & 0.68 & 0.02 \\
\quad no torque input & 0.00 & 0.60 & 0.60 & 0.09 & 0.43 & 0.02 \\
TA-VLA & 0.15 & 0.92 & 0.79 & 0.13 & 0.73 & 0.01 \\
FACT (Joint) & 0.16 & 0.94 & 0.81 & 0.14 & 0.62 & 0.00 \\
\midrule
\multicolumn{7}{l}{\textit{Plug, 46 recordings}} \\
\pifive & 0.01 & 1.02 & 1.02 & 0.20 & 0.83 & 0.01 \\
TA-VLA & $-0.04$ & 0.79 & 0.83 & 0.11 & 0.78 & 0.02 \\
FACT (Joint) & 0.14 & 1.07 & 0.95 & 0.19 & 0.69 & 0.01 \\
\bottomrule
\end{tabular}
\end{table}
\paragraph{What the residual output contains.}
On the 89 held-out recordings, the residual on each VLA's reached-position base raises CFR from at most 0.16 to 0.79--1.07 (\cref{tab:suppl_decomp}). 
The target in \mainref{eq:target}{Eq.~(8)} has two components, the disparity and the base's motion-prediction error $m_{t,k}=q_{t+k+1}-\hat q_{t+k+1}$; we fit $\hat\delta_{t,k}\approx\alpha\Delta_{t+k+1}+\beta m_{t,k}$ to see which one the residual output carries.
The output is dominated by the disparity: $\alpha$ is 0.79--1.02 and $R^2_\Delta$ 0.62--0.83, while $\beta$ is at most 0.20 and $R^2_m$ at most 0.03.
Without torque input (\pifive, USB), $\alpha$ falls from 0.81 to 0.60 and $R^2_\Delta$ from 0.69 to 0.43: the torque input supplies much of the disparity in the residual output.

\section{Implementation and evaluation details}
\label{sec:suppl_training}
This section gives the details that the main paper refers to: how the VLAs are adapted and FACT (Wrench) receives its wrench, how CFR is computed, how the residual is built, trained and selected, and how the real-robot results are evaluated and compared.

\begin{figure*}[t]
\centering
\includegraphics[width=\textwidth]{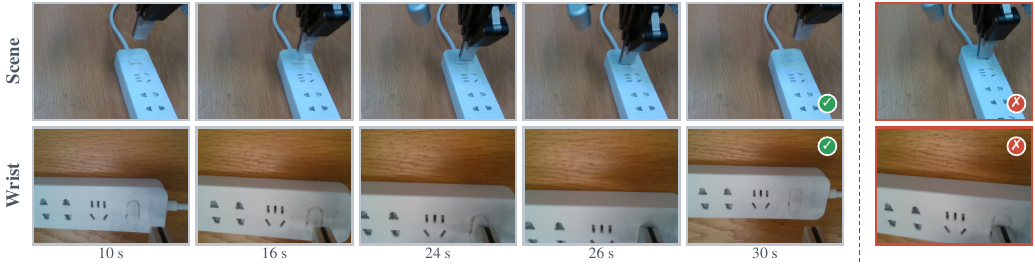}
\caption{\textbf{One UR5e Button trial of \pifive{} + \extra{}.} Frames from the policy's scene camera (top) and wrist camera (bottom) at the same five policy calls, from the approach through the press to the lift. Right: a failed trial of the command-trained \pifive{} at its closest approach; the finger reaches the button but does not switch it.}
\label{fig:suppl_ur_button}
\end{figure*}
\paragraph{VLA adaptation.}
Every single-task VLA, trained on commands or on reached positions, is fine-tuned with LoRA for 30{,}000 steps from the same \pifive{} initialization, except TA-VLA, which keeps its released \pizero{} backbone. FACT uses the logit-normal flow-time schedule from its released code. The shared \pifive{} is described in \cref{sec:suppl_shared}.

\paragraph{Flange wrench for FACT (Wrench).}
The command-trained FACT (Wrench) reads the UR5e wrist sensor directly, as in the original FACT. Everywhere else, on the iiwa and in every \extra{} base, we reconstruct the flange wrench from external joint torque, measured by the iiwa sensors for the baseline and estimated by our observer with \extra{}, by damped least squares, assuming end-effector contact:
\[
  w=(JJ^\top+\lambda^2I)^{-1}J\tau^{ext},\qquad \lambda=0.2,
\]
where $J(q)$ is the flange Jacobian in the base frame and $\tau^{ext}=J^\top w$. Each component of $w$ then passes a soft deadzone of 2\,N for forces and 0.5\,Nm for torques, and the wrench is expressed in the flange frame. On the UR5e, whose estimate is defined only up to a common scale (\cref{sec:suppl_estimator}), the \extra{} base uses no deadzone (and $\lambda=10^{-3}$), so the wrench scales with the estimate and FACT's per-channel normalization removes the scale.

\paragraph{Contact-force recovery.}
CFR projects the offset of the predicted command from the demonstrated reached position onto the demonstrated disparity:
\begin{equation}
  \mathrm{CFR}=\frac{\sum_{(t,k)\in\mathcal{C}}(\hat q^{c}_{t+k}-q_{t+k+1})^{\top}\Delta_{t+k+1}}
                    {\sum_{(t,k)\in\mathcal{C}}\Delta_{t+k+1}^{\top}\Delta_{t+k+1}},
  \label{eq:cfr}
\end{equation}
where $\hat q^{c}_{t+k}$ is the command for step $t{+}k$ predicted at step $t$ (\mainref{eq:command}{Eq.~(7)}; the base's own prediction when no residual is added), $k<H_e$ covers the executed steps, and $q_{t+k+1}$ and $\Delta_{t+k+1}$ are the demonstrated reached position and disparity, all restricted to A1--A4.
$\mathcal{C}$ contains the pairs $(t,k)$ whose reached frame $t{+}k{+}1$ is in contact: the A1--A4 norm of the sensor-based external torque exceeds 3\,Nm after subtracting its per-joint median over the first fifteen policy frames, a signal used for evaluation only. CFR is not clipped: it is negative when the predicted offset opposes the demonstrated disparity and exceeds one when it overshoots.

\paragraph{Residual architecture.}
The single-arm residual on the iiwa has 1{,}020{,}274 parameters (\cref{tab:suppl_arch}). On the UR5e, with $J{=}6$, the same architecture has 1{,}003{,}508 parameters. 
On Unplug, it covers both arms ($J{=}14$, 16-dimensional state) with the same layers.
It reads and corrects only the first $H_r{=}20$ of the $H{=}50$ plan steps: the first $H_e{=}10$ are executed before replanning, so the uncorrected steps are never executed. Separate MLPs encode the joint state, the $H_r$ plan steps relative to the current position, and the 31-frame torque history, whose frames share one encoder before the ordered window is embedded. An auxiliary branch predicts the next ten torque frames from these features; it is supervised with the future torque from the same source as the input, and the head receives its prediction with gradients stopped, at training and execution alike. The head maps all features to $H_r$ offsets for the $J$ joints. Hidden layers use SiLU, and the output layer is initialized to zero.

\begin{table}[t]
\centering
\caption{\textbf{Residual layers} (single arm; $J{=}7$ on the iiwa, 6 on the UR5e). The state holds the joints and the gripper.}
\label{tab:suppl_arch}
\footnotesize
\begin{tabular}{ll}
\toprule
Module & Layers \\
\midrule
State encoder & $(J{+}1)\to32\to32$ \\
Plan encoder ($H_r{=}20$ steps) & $20J\to128\to64$ \\
Torque, per frame (shared) & $J\to64\to32$ \\
Torque, 31-frame window & $992\to128\to64$ \\
Future-torque branch & $160\to256\to256\to10J$ \\
Future-torque encoder & $10J\to128\to64$ \\
Head & $224\to512\to512\to512\to20J$ \\
\bottomrule
\end{tabular}
\end{table}

\paragraph{Objective and optimization.}
The target is $\delta^\star$ of \mainref{eq:target}{Eq.~(8)}, the demonstrated command minus the frozen base prediction, which contains the demonstrated disparity and the base's motion-prediction error. On a minibatch $\mathcal{B}$ of
frames, the residual minimizes
\begin{align}
    \mathcal{L}_\delta&=\frac{1}{JN_w}\sum_{t\in\mathcal{B}}\sum_{k=0}^{H_r-1}
        w_k v_{t,k}\big\lVert S^{-1}(\hat\delta_{t,k}-\delta^\star_{t,k})\big\rVert^2, \nonumber\\
    \mathcal{L}_\tau&=\frac{1}{|\mathcal{B}|H_\tau J}\sum_{t\in\mathcal{B}}\sum_{i=1}^{H_\tau}
        \big\lVert\hat z_{t,i}-z_{t+i}\big\rVert^2, \nonumber\\
    \mathcal{L}&=\mathcal{L}_\delta+\lambda_\tau\mathcal{L}_\tau ,
    \label{eq:supp_loss}
\end{align}
with $J$ as in the main paper. $S=\operatorname{diag}(\sigma_1,\ldots,
\sigma_J)$ holds the per-joint RMS of $\delta^\star$ over the training frames, so targets are scaled per joint without
centering; $w_k$ is 1 on the $H_e$ executed steps and 0.3 on the remaining $H_r-H_e$; $v_{t,k}\in\{0,1\}$ masks steps past
the episode end; and $N_w=\sum_{t\in\mathcal{B}}\sum_k w_k v_{t,k}$. The future-torque term compares the
auxiliary branch's prediction $\hat z_{t,i}$ for frame $t+i$ with the standardized, noise-free torque $z_{t+i}$ from
the same source as the residual input, with $H_\tau=10$ and $\lambda_\tau=0.5$. State, plan and torque inputs are
standardized, and missing initial history repeats the first torque frame.

We use AdamW for 3{,}000 steps, batch size 256, learning rate $10^{-3}$, 100 warm-up steps, cosine decay and weight
decay 0.01. Dropout is 0.1, and normalized torque noise has standard deviation 0.1. The VLA remains frozen throughout
residual fitting. At execution, both models are queried again every $H_e$ steps at 15\,Hz, and the gripper action comes from the base.

\paragraph{Checkpoint selection.}
The validation episodes, the 20\% of base-training episodes held out from residual training, select the residual checkpoint from the frozen VLA's cached predictions. Among checkpoints whose RMS offset on contact-free frames is below 3\,mrad, we take the one with the lowest contact-command error, both measured on A1--A4 over the $H_e$ executed steps; if none meets the bound, the lowest contact-command error is taken. For \extra, contact is detected here from our estimate: an A1--A4 norm above 3\,Nm after subtracting the median of the first fifteen frames.

\paragraph{Real-robot trials and statistics.}
Each real-robot cell is one trained policy, from a single training seed, evaluated in twenty trials; a cell that
appears in several tables reports the same trials. \cref{fig:suppl_ur_button} shows one such trial, \pifive{} + \extra{} on UR5e Button, in the images that the policy receives at its calls, about one second apart. Success rates are compared with two-sided Fisher exact tests on the
pooled counts of the compared cells, and with a Cochran--Mantel--Haenszel test when stratified by task. \pifive{} + \extra{} outperforms the command-trained \pifive{} over the four KUKA tasks of \mainref{tab:main}{Table~1} ($p=4.9\times10^{-9}$;
stratified $1.4\times10^{-8}$), command labels outperform reached-position labels over the twelve policy--task cells of
\mainref{tab:label}{Table~2} ($p=6.6\times10^{-35}$), and the sensor and estimated torque inputs of
\mainref{tab:torque_ablation}{Table~4} show no significant difference ($p=0.64$). Offline seed ranges and means in
\cref{sec:suppl_residual} span three residual training seeds on one frozen base.

\section{Sharing across tasks}
\label{sec:suppl_shared}
This section describes the two shared settings of \mainref{tab:main}{Table~1}: one \pifive{} serves all four KUKA tasks, with either one residual per task or a single residual for all tasks.

\paragraph{Cross-task base.}
A single \pifive{} is fully fine-tuned on the reached positions of all four KUKA tasks, from the same initialization and for the same 30{,}000 steps as the single-task VLAs. It reads the state of both arms, predicts their reached positions, selects the task from the language instruction, and is frozen afterwards. Its command-trained reference in \mainref{tab:main}{Table~1} uses the same architecture and recipe on commanded positions.

\paragraph{Cross-task residual.}
The per-task residuals on this base use the design of \mainref{sec:residual}{Sec.~3.3} unchanged. Sharing one
residual across tasks takes only two changes. First, the residual covers the joints of both arms on every task: it reads the estimated
external torque history of both arms, the robot state and the base's motion plan, and on the single-arm tasks only the
offsets of Arm~1 are supervised and applied. Second, besides the three input branches of
\mainref{sec:residual}{Sec.~3.3}, the task enters as a one-hot vector through its own branch ($4\to64\to32$). We train
this residual once on the cached base predictions of all four tasks, with task-balanced batches and the same training schedule as a per-task residual.

\fi

\end{document}